\documentclass[letterpaper]{article}
\usepackage{aaai2027}
\usepackage[hyphens]{url}
\usepackage{graphicx}
\usepackage{natbib}
\usepackage{caption}
\usepackage{booktabs}
\usepackage{amsmath}
\usepackage{amssymb}
\title{IsoCal-TTA: Label-Free Online Calibration for Test-Time Adaptation (Student Abstract)}

\author{
    Vineet Yadav\textsuperscript{\rm 1},
    Nisarg Trivedi\textsuperscript{\rm 2},
    Vishnu Prasad V\textsuperscript{\rm 3},
    Sudipta Roy\textsuperscript{\rm 4}
}
\affiliations{
    \textsuperscript{\rm 1}Guru Gobind Singh Indraprastha University, New Delhi, India\\
    \textsuperscript{\rm 2}Dhirubhai Ambani University, India\\
    \textsuperscript{\rm 3}S.P. Jain Institute of Management \& Research (SPJIMR), India\\
    \textsuperscript{\rm 4}University of New South Wales, Bengaluru, India\\
}

\begin{document}

\maketitle

\begin{abstract}
Test-time adaptation (TTA) can recover accuracy under distribution shift,
but entropy minimization can alter the confidence--correctness relationship,
making fixed post-hoc calibration ineffective under confidence drift. We
propose IsoCal-TTA, a strictly causal, label-free calibration method that
uses an instance-level correctness proxy from prediction consistency under
style- and content-perturbed feature variants to supervise an isotonic
mapping refit after each batch using preceding unlabeled samples. On
CIFAR-10-C (ResNet-18, 15 corruptions, 5 severities, 3 seeds),
IsoCal-TTA reduces TENT's ECE from 7.26--14.12\% to 2.72--4.73\%
(61.8--66.5\% relative reduction) while changing accuracy by at most
0.05 percentage points. It also reduces ECE by 1.10--4.60 points over
labeled temperature scaling and 4.17--10.19 points over EATA and SAR.
The correctness proxy achieves mean AUROC 0.820 for distinguishing
correct from incorrect predictions across 75 corruption--severity
conditions. On a dynamic non-stationary stream without model resets,
IsoCal-TTA reduces ECE by 64.8\% (19.65\% to 6.92\%) relative to TENT.
An ablation shows that isotonic calibration further reduces ECE by
1.90--2.51 points beyond the instance-level signal, demonstrating
separate contributions from signal quality and population-level
calibration.
\end{abstract}

\begin{links}
\link{Code}{https://github.com/VINEET-YDV/IsoCal}
\end{links}

\begin{figure*}[t]
\centering
\includegraphics[width=\textwidth]{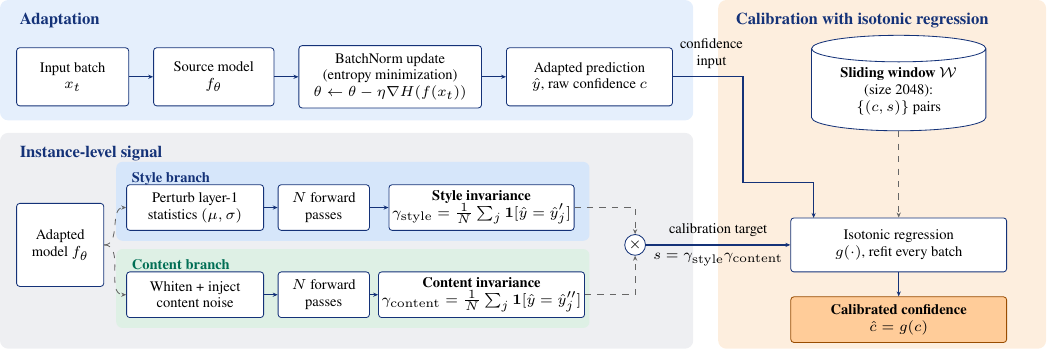}
\caption{Overview: IsoCal-TTA separates correctness-proxy construction
from confidence calibration. Style- and content-consistency provide a
label-free correctness proxy $s$, which supervises an evolving isotonic
mapping $g$ from confidence $c$ to calibrated confidence $\hat c$.}
\label{fig:architecture}
\end{figure*}

\section{Introduction}
Entropy-minimization methods such as TENT \citep{wang2021tent} can recover
accuracy under corruption by adapting the model online, but adaptation
can also change the confidence--correctness relationship
\citep{press2024entropy}. Temperature scaling \citep{guo2017calibration} requires labeled calibration data and applies a fixed correction, while SICL
\citep{nam2026sicl} estimates label-free instance-level correctness
from prediction consistency. We instead use such consistency as
label-free supervision for an evolving population-level
confidence--correctness mapping over the unlabeled test stream.

We propose IsoCal-TTA, which uses a label-free instance-level correctness
proxy to learn an evolving population-level confidence--correctness
mapping. Unlike instance-level correctness estimation, IsoCal-TTA
explicitly models how model confidence relates to correctness across the
recent test stream and refits this mapping online using only preceding
samples. This separation allows TTA to adapt predictions while the
calibration layer independently tracks confidence drift under a strictly
causal protocol.

\section{Method}

IsoCal-TTA separates two decisions: how the model is adapted under
distribution shift and how much its resulting confidence should be
trusted.

The model is adapted on each target batch using TENT's
entropy-minimization procedure \citep{wang2021tent}, while calibration
is applied separately to the resulting confidence scores. Calibration
only transforms confidence values and does not change predicted classes.

For each sample, we compute a label-free correctness proxy from
prediction consistency under style and content perturbations. A
whiten-and-restyle operation applied to penultimate-layer feature
statistics produces a style-invariance score
$\gamma_{\text{style}}$, while an analogous content perturbation produces
$\gamma_{\text{content}}$. We combine the two as
\begin{equation}
s = \gamma_{\text{style}}\gamma_{\text{content}},
\end{equation}
so a high score requires consistency under both perturbation types.
The perturbation-consistency signals are positively associated with
correctness in an offline diagnostic; the fused signal achieves mean
AUROC 0.820 across 75 severity--corruption conditions, ranging from
0.745 to 0.851. Ground-truth labels are used only for this diagnostic,
never for adaptation or calibration. Unlike SICL's instance-level correctness estimate, $s$ provides label-free supervision for estimating the evolving population-level relationship between confidence and correctness.

Let $c_i$ denote the raw confidence and $s_i$ the corresponding
correctness proxy. IsoCal-TTA fits an isotonic regression
\begin{equation}
g_t = \operatorname{IsoReg}\left(\{(c_i,s_i):i\in W_{t-1}\}\right),
\qquad
\hat{c}_t = g_t(c_t),
\end{equation}
where $W_{t-1}$ contains the preceding 2048 unlabeled samples and
$g_t(c)\approx\mathbb{E}[s\mid c]$. We use a
2048-sample window because it gives the lowest mean ECE among the
evaluated window sizes in the supplementary material. For strict
causality, batch $t$ is calibrated using only preceding samples; its
$(c_t,s_t)$ pairs enter the window only after calibration and are used
to refit the map for batch $t+1$.

\section{Results}
We evaluate on CIFAR-10-C \citep{hendrycks2019cifar10c}, derived from
CIFAR-10 \citep{krizhevsky2009learning}, using a CIFAR ResNet-18 over
all 15 corruption types, five severities, and three random seeds.
ECE is averaged over corruptions and seeds. Baselines include TENT,
EATA, SAR, labeled source-domain temperature scaling, SICL, and an
ablation replacing the proposed instance signal with flip agreement.

\begin{table}[t]
\centering
\small
\setlength{\tabcolsep}{3pt}
\begin{tabular}{lccccc}
\toprule
Method & Sev 1 & Sev 2 & Sev 3 & Sev 4 & Sev 5 \\
\midrule
TENT & 7.26 & 8.45 & 9.79 & 11.72 & 14.12 \\
EATA & 7.18 & 8.69 & 10.11 & 12.22 & 14.92 \\
SAR & 6.89 & 8.35 & 9.74 & 11.80 & 14.36 \\
TENT + Temp. Scaling & 3.82 & 4.73 & 5.89 & 7.33 & 9.33 \\
SICL (reimplemented) & 4.62 & 5.18 & 5.68 & 6.32 & 7.24 \\
IsoCal (flip) & 6.16 & 6.85 & 7.57 & 8.30 & 9.58 \\
\textbf{IsoCal-TTA (full)} & \textbf{2.72} & \textbf{3.23} & \textbf{3.50} & \textbf{4.05} & \textbf{4.73} \\
\bottomrule
\end{tabular}
\caption{Mean ECE (\%) on CIFAR-10-C over 15 corruptions and three
seeds. Lower is better.}
\label{tab:severity}
\end{table}

Table~\ref{tab:severity} shows that IsoCal-TTA achieves the lowest ECE
at every severity, reducing TENT's severity-5 ECE from 14.12\% to
4.73\%. Calibration does not alter predicted classes, and adaptation
accuracy differs from TENT by at most 0.05 percentage points.
The isotonic layer further reduces ECE by 1.90--2.51 points beyond the
instance-level signal, while replacing the proposed signal with flip
agreement consistently degrades calibration.

\noindent\textbf{Dynamic stream.}
To directly test whether online recalibration helps when the
confidence--correctness relationship changes over time, we construct a
non-stationary severity-5 stream that switches among all 15 corruption
types without resetting the model. Across 400 batches and three seeds,
IsoCal-TTA reduces mean windowed ECE from 19.65\% for TENT to 6.92\%,
a 12.73-point reduction, and also improves over labeled source-domain
temperature scaling. The strict causal protocol prevents the current
batch from contributing to the calibrator used for that batch.

\begin{table}[t]
\centering
\small
\begin{tabular}{@{}p{0.62\columnwidth}r@{}}
\toprule
Method & Mean ECE $\pm$ std \\
\midrule
TENT & 19.65 $\pm$ 5.24 \\
TENT + Temp. Scaling & 16.27 $\pm$ 5.05 \\
SICL (reimplemented) & 9.42 $\pm$ 2.06 \\
IsoCal (flip) & 11.81 $\pm$ 2.61 \\
\textbf{IsoCal-TTA (full)} & \textbf{6.92 $\pm$ 1.96} \\
\bottomrule
\end{tabular}
\caption{Mean ECE (\%) on a dynamic, non-stationary CIFAR-10-C stream
at severity 5. Results use 400 batches and 20 consecutive evaluation
windows per seed across three seeds ($n=60$ windows).}
\label{tab:dynamic}
\end{table}

\noindent\textbf{Window Sensitivity.}
We evaluated five preceding-window sizes: 512, 1024, 2048, 4096, and
8192 samples. The corresponding mean ECE values are 3.872, 3.793,
3.773, 3.816, and 3.898, respectively. The 2048-sample window gives
the lowest mean ECE among the evaluated settings, while performance
remains relatively stable across the tested range.

\section{Discussion and Limitations}
IsoCal-TTA separates prediction adaptation from confidence calibration
by using a label-free consistency signal to track the evolving
population-level confidence--correctness relationship. The approach
assumes that this proxy remains positively associated with correctness
under the target shift and may lag under abrupt changes because it uses
only preceding samples. Evaluation is currently limited to CIFAR-10-C
and a synthetic non-stationary corruption stream; future work will
study broader architectures, datasets, real temporal shifts, and
failure modes where the proxy becomes unreliable.

\bibliography{references}

\end{document}